\documentclass{article}
\usepackage{spconf,amsmath,amssymb,graphicx,booktabs,array,url}
\usepackage[T1]{fontenc}
\usepackage{times}
\AtBeginDocument{%
  \setlength{\abovedisplayskip}{5pt plus 1pt minus 2pt}
  \setlength{\belowdisplayskip}{5pt plus 1pt minus 2pt}
  \setlength{\abovedisplayshortskip}{2pt plus 1pt}
  \setlength{\belowdisplayshortskip}{4pt plus 1pt minus 1pt}
}
\newcommand{\pmv}[2]{#1\!\pm\!#2}
\title{\vspace{-0.2cm}GazeLIFT: Gaze-Guided Few-Shot Adaptation for Medical Image Segmentation}
\name{\parbox{\dimexpr\textwidth-12pt\relax}{\centering Mohammed Oussama Benyahia$^1$, Marouane Tliba$^1$, Mohamed Amine Kerkouri$^1$, Taifour Yousra$^1$,\\ Bin Wang$^2$, Zuheng Ming$^1$, Azeddine Beghdadi$^1$, Alessandro Bruno$^3$, Ulas Bagci$^2$, Aladine Chetouani$^1$}}
\address{$^1$L2TI, Institut Galilée, Sorbonne Paris Nord, France $^2$Northwestern University, USA $^3$ IULM, Milan, Italy
\vspace{-0.3cm}}

\makeatletter
\long\def\@makecaption#1#2{\vskip 6pt
\setbox\@tempboxa\hbox{#1. #2}
\ifdim\wd\@tempboxa>\hsize #1. #2\par\else
\hbox to\hsize{\hfil\box\@tempboxa\hfil}\fi}
\makeatother
\begin{document}
\ninept
\maketitle
\begin{abstract}Expert gaze guides target localization but does not delineate boundaries, particularly in low-contrast medical images. Training-free feature refinement does not learn task-specific transformations of pretrained representations. We propose \textbf{GazeLIFT}, a gaze-guided, parameter-efficient adaptation framework that combines semantic conditioning with wavelet-based image-detail fusion. Expert fixations guide foreground--background feature contrast across multiple depths of a frozen DINOv3 encoder, while a learnable lifting-wavelet transform followed by fixed average pooling provides complementary spatial detail during decoding. Experiments on Kvasir-SEG and NCI-ISBI show that GazeLIFT outperforms the existing state-of-the-art methods achieving 93.35\% and 89.24\% mean Dice, respectively, with only 0.82 million trainable parameters, excluding the frozen encoder. Notably, in the few-shot setting, GazeLIFT achieves mean Dice scores of 83.16\% and 80.85\% using only nine training masks on Kvasir-SEG and six on NCI-ISBI, respectively, demonstrating its effectiveness under extremely limited training annotations. Code, implementation and  Demo  are available at on Hugging Face \url{https://github.com/MohammedOussamaBEN/GazeLIFT}.
\end{abstract}


\begin{figure*}[t]
\vspace{-0.5cm}
\centering\includegraphics[width=0.80\textwidth]{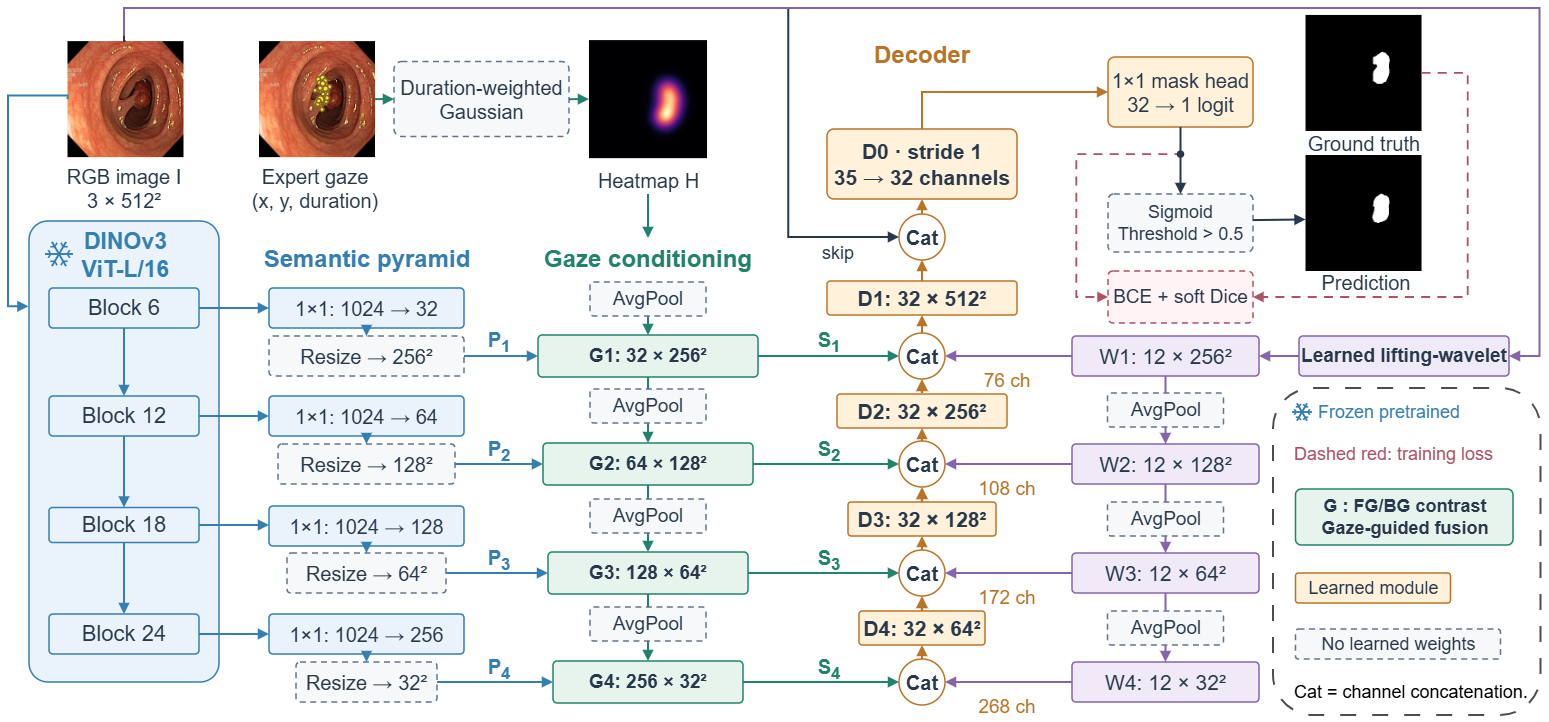}
\vspace{-0.1cm}
\caption{Overview of the proposed method GazeLIFT.}
\label{fig:arch}
\vspace{-0.1cm}
\end{figure*}

\vspace{-0.25cm}
\section{Introduction}
\vspace{-0.2cm}

Accurate medical image segmentation requires pixel-wise
annotations that demand substantial expert effort.
Supervised approaches such as U-Net and nnU-Net achieve
strong performance \cite{unet,nnunet}, but their adaptation
to new tasks depends on suitable annotated data.
Self-supervised vision models offer an alternative by
learning transferable visual representations from large-scale
unlabeled images, reducing the need to learn features
from scratch. Recent models such as DINOv3 provide rich representations \cite{dinov3}, whose potential for
medical image segmentation has been demonstrated by
Dino U-Net \cite{dinounet}.



In parallel, previous studies have shown the
potential of expert gaze as spatial guidance for medical
image segmentation.
GazeMedSeg~\cite{gazemedseg} and
GradTrack~\cite{gradtrack} use gaze for weak supervision,
whereas GazeSAM~\cite{gazesam} and
GazeMedSAMv2~\cite{gazemedsam} exploit gaze for spatial prompting.
GazeRefine~\cite{gazerefine} constructs gaze-anchored
prototypes in frozen DINOv3 features for training-free
segmentation. Although these methods establish the value
of gaze, sparse fixations do not delineate boundaries.

To address these limitations, we introduce \textbf{GazeLIFT}, a parameter efficient framework combining gaze-conditioned
semantic adaptation with wavelet-based image-detail fusion.
Our contributions are:
\textbf{(i) Parameter-efficient gaze-conditioned adaptation:}
we adapt multi-depth features from a frozen DINOv3 encoder
with fixation heatmaps and foreground--background feature
contrast, outperforming existing methods with only 0.82M trainable parameters.
\textbf{(ii) Lightweight detail pathway:} We introduce an
eight-parameter learnable lifting-wavelet pathway that provides boundary detail missed by sparse fixations and patch-level features, particularly benefiting low-contrast images at negligible cost.
\textbf{(iii) Few-shot target-task adaptation:} We demonstrate that GazeLIFT remains effective under extremely limited training annotations, achieving 83.16\% and 80.85\% mean Dice with only nine Kvasir-SEG and six NCI-ISBI training masks, respectively.

\vspace{-0.3cm}
\section{Proposed Method}
\vspace{-0.15cm}
\label{sec:method}

The proposed GazeLIFT addresses two complementary challenges of gaze-guided
segmentation: adapting pretrained representations to the target
task and recovering spatial details that sparse fixations cannot
explicitly describe. As illustrated in Fig.~\ref{fig:arch},
the framework combines gaze-conditioned semantic adaptation
with a learnable wavelet pathway, integrating both representations
through a lightweight segmentation decoder.

\vspace{-0.45cm}
\subsection{Gaze-conditioned semantic adaptation}
\vspace{-0.15cm}

Rather than relying solely on training-free feature refinement,
GazeLIFT learns task-specific transformations of pretrained
representations while keeping the encoder frozen.
Given an image $I\in\mathbb{R}^{3\times512\times512}$,
frozen pretrained DINOv3 ViT-L/16 provides features
$F_s\in\mathbb{R}^{1024\times32\times32}$ from blocks
6, 12, 18 and 24. Sampling these depths exposes the decoder
to representations from different encoder stages.
Separate learned $1\times1$ convolutions adapt and compress
the features to $c_s\in\{32,64,128,256\}$ channels,
followed by eight-group normalization and GELU.
Group normalization avoids dependence on batch statistics.
Fixed bilinear resizing produces projected feature maps
$P_s$ at resolutions $256\times256$, $128\times128$,
$64\times64$ and $32\times32$, respectively, aligning
the semantic features with the decoder resolutions.
Coarser grids receive more channels; the wavelet pathway
supplies local image detail.
To introduce expert guidance, sparse fixations are converted
into a heatmap $H$ by the \emph{Duration-weighted Gaussian}
 branch in Fig.~\ref{fig:arch}.
Let $(u,v)\in\Omega=\{0,\ldots,511\}^{2}$ denote horizontal
and vertical pixel coordinates. For $J$ normalized
fixations $(x_j,y_j)$, their input-grid positions are
$q_j=(q_j^x,q_j^y)=(511x_j,511y_j)$.

The weight $w_j$ is obtained by min--max normalizing
fixation durations within each image. When all durations
are equal, we assign $w_j=1$ to every fixation.
Let $A(u,v)$ denote the unnormalized sum of
duration-weighted Gaussian fixation responses at pixel
$(u,v)$, and let $H(u,v)$ denote the corresponding
gaze heatmap value normalized to $[0,1]$:
\begin{equation}
\begin{aligned}
A(u,v)&=\sum_{j=1}^{J}w_j
\exp\!\left[-\frac{(u-q_j^x)^2+(v-q_j^y)^2}
{2\sigma^2}\right],\\
H(u,v)&=\frac{A(u,v)}
{\max_{(a,b)\in\Omega}A(a,b)}.
\end{aligned}
\label{eq:gaze}
\end{equation}
Here $(a,b)$ ranges over all image pixels to determine
the normalization maximum. The Gaussian bandwidth
$\sigma$ controls the spatial spread around each fixation
and is measured in resized input pixels.
The reported baseline uses $\sigma=32$ for Kvasir-SEG
and $8$ for NCI-ISBI. Average pooling produces $H_s$
at each semantic resolution, aligning gaze with $P_s$.

Since gaze identifies attended regions rather than complete
object boundaries, we summarize gaze-associated features and their spatial
complement using soft foreground and
background candidate prototypes, $\mu_s^{\mathrm{FG}}$
and $\mu_s^{\mathrm{BG}}$, respectively. At level $s$, $\Omega_s$ denotes the spatial
locations in $P_s$, with feature vectors
$P_s(u,v)\in\mathbb{R}^{c_s}$. The prototypes are computed as
\begin{equation}
\begin{aligned}
\mu_s^{\mathrm{FG}}
&=\frac{\sum_{(u,v)\in\Omega_s}
H_s(u,v)P_s(u,v)}
{\sum_{(u,v)\in\Omega_s}H_s(u,v)},\\
\mu_s^{\mathrm{BG}}
&=\frac{\sum_{(u,v)\in\Omega_s}
[1-H_s(u,v)]P_s(u,v)}
{\sum_{(u,v)\in\Omega_s}[1-H_s(u,v)]}.
\end{aligned}
\label{eq:prototypes}
\end{equation}
These prototypes summarize features associated with
expert attention and its spatial complement, without
assuming that gaze provides ground-truth segmentation labels.

At feature-grid location $(u,v)$, $C_s(u,v)$ denotes
the positive part of the difference between cosine
similarities to the foreground and background prototypes:
\begin{equation}
\begin{aligned}
C_s(u,v)=\operatorname{ReLU}\big[
&\cos(P_s(u,v),\mu_s^{\mathrm{FG}})\\
-&\cos(P_s(u,v),\mu_s^{\mathrm{BG}})\big].
\end{aligned}
\label{eq:contrast}
\end{equation}
For numerical stability, the implementation floors
normalization denominators and disables contrast when
either candidate has negligible weight.
The resulting map identifies locations whose representations
are more similar to gaze-associated features than to their
complement, allowing semantic guidance to extend beyond
the directly observed fixation regions.

Finally, the original projected features, spatial gaze
heatmap, and contrast map are combined through a trainable
conditioning layer:
\begin{equation}
S_s=\operatorname{GELU}\left(
\operatorname{GN}\left(
\operatorname{Conv}_{1\times1}
[P_s,H_s,C_s]\right)\right).
\label{eq:conditioning}
\end{equation}

This operation learns how to combine visual information,
expert localization, and relative feature similarity
for the segmentation task. Gradients propagate through
the conditioning and prototype computations to the learned
projections, while DINOv3 remains frozen.

\subsection{Wavelet detail and segmentation decoding}

Although gaze-conditioned semantic representations provide
target-related information, sparse fixations do not explicitly
describe object contours. Moreover, pretrained patch-level
features may not retain all the spatial information required
for precise segmentation. To complement these representations,
GazeLIFT introduces a direct image pathway based on a learnable
lifting-wavelet transform~\cite{lifting} (purple branch in
Fig.~\ref{fig:arch}), whose multi-scale detail features
$W_1$--$W_4$ are fused into the decoder.

A single separable lifting transform is applied to RGB
using shared prediction and update filters initialized
to Haar. Eight trainable scalars parameterize the transform.
Four subbands per color channel, scaled by $1/2$, produce
$W_1\in\mathbb{R}^{12\times256\times256}$.
Three fixed $2\times2$ average-pooling operations generate
$W_2$, $W_3$ and $W_4$ at resolutions $128^2$, $64^2$
and $32^2$, respectively. Thus, only the initial lifting
transform is learned; the subsequent detail pyramid
uses parameter-free pooling.

At the deepest grid, concatenating $S_4$ and $W_4$ produces
268 channels. Successive decoder inputs contain
268, 172, 108 and 76 channels, combining the previous
decoder output, the corresponding conditioned semantics
and the 12-channel detail features where available.
Each unit applies a stride-2 $3\times3$ transpose convolution
to 32 channels, GN and GELU, followed by a $3\times3$
convolution with GN and GELU. At full resolution, concatenating
the decoder output with RGB produces 35 channels.
The final unit uses stride 1 and retains 32 output channels;
a $1\times1$ head then predicts one segmentation logit
per pixel.

The adaptation network contains 817,993 trainable
parameters, excluding the frozen DINOv3 encoder, which
remains part of inference.

\vspace{-0.5cm}
\section{Experimental Setup}
\vspace{-0.05cm}
We evaluate GazeLIFT on Kvasir-SEG polyp images
\cite{kvasir} and NCI-ISBI prostate MRI \cite{nci},
using expert fixations from GazeMedSeg \cite{gazemedseg}.
The training/validation/test splits contain 810/90/100
images and 599/73/117 slices, respectively, with
patient-disjoint MRI partitions (45/6/8 patients).
Images are resized to $512\times512$ and ImageNet-normalized;
MRI slices are min--max normalized and replicated to RGB.
We train the adaptation modules using AdamW
($2\times10^{-4}$, weight decay $10^{-4}$), an effective
batch size of eight, and BCE plus soft Dice loss.
Training runs for up to 80 epochs. The frozen
DINOv3 encoder is shared across experiments, and expert
gaze is required at inference.

We report mean Dice (\%) and evaluate component and backbone
ablations under shared data splits and training settings.
A matched nnU-Net + gaze baseline receives the fixation
heatmap as an additional input channel and is trained
from scratch under the same supervision and optimization
protocol. For reduced-mask experiments, nested training
subsets range from 1\% to 100\%, with fixed validation
cohorts (90/73 masks) and test cohorts (100/117 masks).
At 1\%, only nine Kvasir-SEG or six NCI-ISBI training
masks are used. Each fraction receives a matched
optimizer-update budget, with validation-based checkpoint
selection. Validation masks remain additional supervision,
and expert gaze is required at inference.

\begin{figure*}[t]\centering
\vspace{-0.5cm}
\includegraphics[width=0.9\textwidth]{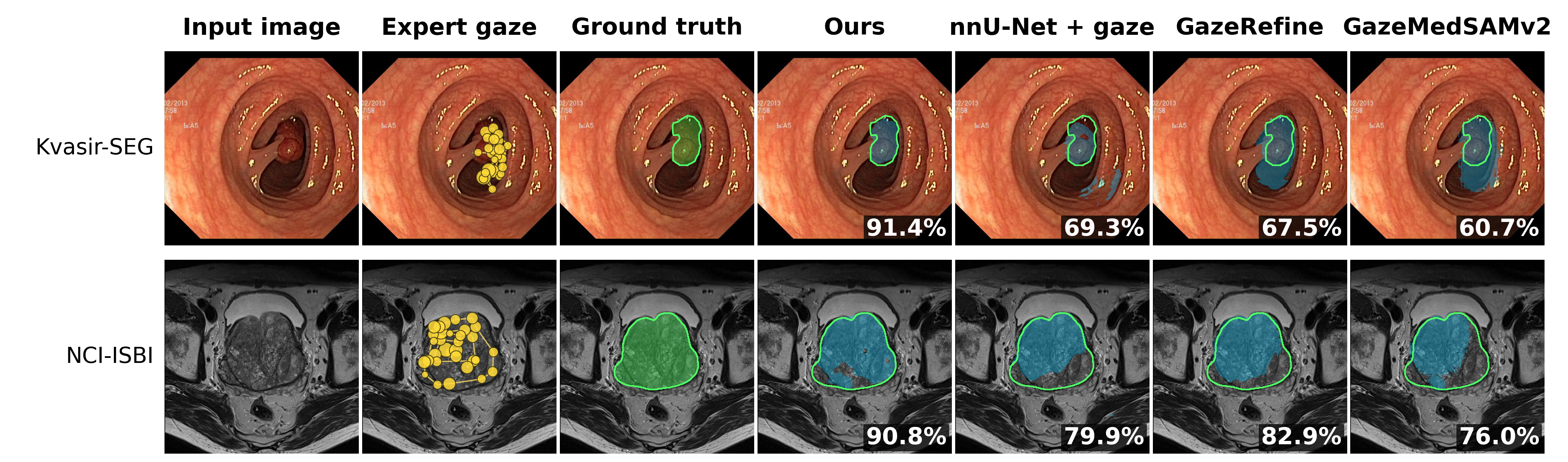}
\vspace{-0.2cm}
\caption{Qualitative results on one test case per dataset with Dice scores (\%) displayed for each
prediction.
Yellow markers and lines indicate expert gaze, with marker size
encoding fixation duration. Green outlines indicate ground truth,
and cyan overlays show predicted masks.}
\label{fig:qual}
\vspace{-0.1cm}
\end{figure*}

\vspace{-0.3cm}
\section{Results}
\vspace{-0.1cm}


\subsection{Quantitative Comparison with State-of-the-Art Methods}
Table~\ref{tab:literature} compares GazeLIFT with nine existing
methods, ranging from established fully and weakly supervised
baselines to recent state-of-the-art gaze-guided approaches,
together with a matched nnU-Net + gaze baseline. GazeLIFT achieves the best performance on both datasets, reaching
93.35\% and 89.24\% mean Dice on Kvasir-SEG and NCI-ISBI, and
outperforming the strongest gaze-guided competitors GazeRefine by 5.25 and GazeMedSAMv2 3.62\%, respectively. Notably, training-free GazeRefine is competitive on Kvasir-SEG (88.10\%) but degrades substantially on low-contrast prostate MRI (80.28\%), highlighting the benefit of learning task-specific adaptation. Against a matched nnU-Net + gaze
baseline trained under an identical protocol, GazeLIFT still yields gains of 2.76 and 1.09\% while using 37$\times$ fewer trainable parameters (0.82M vs.\ 30.00M).

\begin{table}[!th]
\vspace{-0.2cm}
\caption{Comparison with state-of-the-art methods (mean Dice \%
$\pm$ SD). Compared results are reported from the original papers
or GradTrack~\cite{gradtrack}; nnU-Net + gaze is trained under the same protocol as GazeLIFT. Best results in bold. ZS: zero-shot.}
\vspace{1pt}
\label{tab:literature}\centering\setlength{\tabcolsep}{1pt}
\begin{tabular}{llcc}
\toprule
Method & Supervision & Kvasir & NCI-ISBI \\
\midrule
nnU-Net~\cite{nnunet}
& Full & $\pmv{88.41}{0.47}$ & $\pmv{82.43}{0.18}$\\
AGMM~\cite{agmm}
& Point & $\pmv{75.57}{0.84}$ & $\pmv{73.86}{1.26}$\\
DMPLS~\cite{dmpls}
& Scribble & $\pmv{69.23}{0.32}$ & $\pmv{57.44}{0.56}$\\
BoxTeacher~\cite{boxteacher}
& Box & $\pmv{73.33}{1.30}$ & $\pmv{75.60}{1.15}$\\
\midrule
GazeMedSeg~\cite{gazemedseg}
& Gaze & $\pmv{77.80}{1.02}$ & $\pmv{77.64}{0.57}$\\
GradTrack~\cite{gradtrack}
& Gaze & $\pmv{81.01}{0.66}$ & $\pmv{80.25}{0.40}$\\
GazeSAM~\cite{gazesam}
& ZS + gaze & $\pmv{80.43}{0.22}$ & $\pmv{82.60}{0.17}$\\
GazeMedSAMv2~\cite{gazemedsam}
& ZS + gaze & $\pmv{85.19}{0.13}$ & $\pmv{85.62}{0.10}$\\
GazeRefine~\cite{gazerefine}
& ZS + gaze & $\pmv{88.10}{0.14}$ & $\pmv{80.28}{0.11}$\\
\midrule
nnU-Net + gaze~\cite{nnunet}
& Full + gaze & $\pmv{90.59}{0.12}$ & $\pmv{88.15}{0.11}$\\
\textbf{GazeLIFT (ours)}
& Full + gaze
& $\mathbf{\pmv{93.35}{0.08}}$
& $\mathbf{\pmv{89.24}{0.10}}$\\
\bottomrule
\end{tabular}
\vspace{-0.55cm}
\end{table}


\subsection{Qualitative Results}

Figure~\ref{fig:qual} illustrates segmentation results
on selected Kvasir-SEG and NCI-ISBI samples and are compared to state-of-the-art methods. GazeLIFT shows closer agreement with the annotated
polyp contours, whereas competing methods exhibit
over-segmentation. On prostate MRI, GazeLIFT provides
more complete target coverage, particularly along
the lower boundary, where competing predictions
omit portions of the prostate. These examples
complement the quantitative results by illustrating
differences in target localization and boundary alignment.

\subsection{Ablation Study} 

\noindent\textbf{Main component contributions.} Table~\ref{tab:ablation} separates the contribution of gaze
from the conditional benefits of the proposed modules.
\emph{Without expert gaze} lowers mean Dice by 3.30/6.13\% on
Kvasir-SEG/NCI-ISBI, establishing gaze's effect within the
full architecture. \emph{Without wavelet information}
retains gaze guidance but lowers NCI-ISBI mean Dice by 1.61\%,
supporting a complementary contribution from image detail;
\emph{Last DINO depth only} lowers NCI-ISBI mean Dice by
1.93\% but slightly improves Kvasir-SEG, indicating a
dataset-dependent benefit of multi-depth semantics.
Duration weighting and BG subtraction 
have only a marginal effect on performance.

\begin{table}[!th]
\vspace{-0.2cm}
\caption{Ablation study of GazeLIFT components on Kvasir-SEG and
NCI-ISBI (mean Dice \% $\pm$ SD).}

\label{tab:ablation}\centering\setlength{\tabcolsep}{4pt}

\begin{tabular}{lcc}\toprule
Configuration & Kvasir  & NCI-ISBI \\\midrule
Full model & $\pmv{93.35}{0.08}$ & $\pmv{89.24}{0.10}$\\
Without expert gaze & $\pmv{90.05}{0.15}$ & $\pmv{83.11}{0.17}$\\
Unweighted gaze & $\pmv{93.49}{0.09}$ & $\pmv{89.21}{0.10}$\\
FG maps; no BG subtraction & $\pmv{93.25}{0.09}$ & $\pmv{89.18}{0.09}$\\
Without wavelet information & $\pmv{93.31}{0.08}$ & $\pmv{87.63}{0.11}$\\
Without final RGB skip & $\pmv{92.99}{0.10}$ & $\pmv{88.06}{0.12}$\\
Without DINO and its maps & $\pmv{88.66}{0.10}$ & $\pmv{88.67}{0.08}$\\
Last DINO depth only & $\pmv{93.68}{0.08}$ & $\pmv{87.31}{0.12}$\\\bottomrule
\end{tabular}
\end{table}


\noindent\textbf{Statistical analysis across training runs.} Across 15 paired training runs (seeds 40--54), GazeLIFT
 achieves $93.22 \pm 0.44$\%,
compared with $90.28 \pm 0.54$\% without gaze. On NCI-ISBI,
the corresponding results are $87.94 \pm 0.79$\% and
$84.25 \pm 0.88$\%. The mean paired improvements are
2.94\% on Kvasir-SEG (95\% CI: [2.69, 3.18])
and 3.70\% on NCI-ISBI
(95\% CI: [3.11, 4.29]). Both paired confidence intervals exclude zero, supporting
a positive average contribution of gaze on the evaluated
cohorts. GazeLIFT also exhibits lower observed between-run
SD on both datasets, providing evidence of repeatability
across training seeds.


\noindent\textbf{Backbone efficiency.}
Table~\ref{tab:params} compares the numbers of trainable parameters.
GazeLIFT uses 0.82M trainable parameters, versus 5.11M for
Dino U-Net S and 30M for nnU-Net + gaze; DINO-based
counts exclude frozen encoders.
The Small, Base and Large DINOv3 backbones achieve
91.67\%, 92.79\% and 93.35\% mean Dice on Kvasir-SEG,
and 86.86\%, 88.59\% and 89.24\% on NCI-ISBI,
respectively.

\noindent\textbf{Few-shot
target-task adaptation.}
We also evaluate adaptation under
reduced training-mask supervision with matched
optimizer-update budgets. Using only nine Kvasir-SEG
or six NCI-ISBI training masks (1\%), GazeLIFT
achieves mean Dice scores of 83.16\% and 80.85\%,
respectively.
At 50\% supervision, performance increases to
91.53\% and 87.43\%, approaching the full-data
results of 93.35\% and 89.23\%.

\vspace{-0.25cm}
\section{Conclusion}
\vspace{-0.1cm}
GazeLIFT combines gaze-conditioned frozen DINOv3 features
with learnable wavelet detail and compact decoding.
With 0.82M trainable parameters, it achieves 93.35\%
and 89.24\% mean Dice on Kvasir-SEG and NCI-ISBI, respectively.
Component ablations highlight the contribution of expert
gaze and the dataset-dependent benefits of wavelet detail
and multi-depth representations.
Experiments using nine and six training masks demonstrate
few-shot target-task adaptation, with separate validation
supervision and expert gaze at inference.
Future work will investigate additional datasets,
multi-class and multi-instance segmentation, extension
to 3D volumetric images, and gaze-guided training
without requiring gaze at inference.

\begin{table}[!h]
\vspace{-0.2cm}
\caption{Comparison of trainable parameters (M), excluding frozen
encoders for DINO-based methods. Counts for compared methods are
reported from~\cite{dinounet}.}
\label{tab:params}\centering\setlength{\tabcolsep}{2pt}
\vspace{2pt}
\begin{tabular}{lr@{\hspace{10pt}}lr}\toprule Method & Params (M) & Method & Params (M)\\\midrule
nnU-Net~\cite{nnunet} &30.45& SegResNet~\cite{segresnet} &10.26\\
UNet++~\cite{unetpp} &14.39& U-Mamba~\cite{umamba} &63.76\\
U-KAN~\cite{ukan} &9.38& Swin-UMamba$^\dagger$~\cite{swinumamba} &37.76\\
SAM2-UNet~\cite{sam2unet} &5.38& Dino U-Net S~\cite{dinounet} &5.11\\
Dino U-Net B~\cite{dinounet} &11.65& Dino U-Net L~\cite{dinounet} &18.14\\
Dino U-Net 7B~\cite{dinounet} &228.97& nnU-Net + gaze~\cite{nnunet} &30.00\\\midrule
\textbf{GazeLIFT (ours)} &\textbf{0.82}& & \\\bottomrule
\end{tabular}
\vspace{-0.3cm}
\end{table}

\section{Compliance with Ethical Standards}
\vspace{-0.2cm}
This study used existing medical images and expert gaze
annotations. No new participants were recruited.



\bibliographystyle{IEEEbib}
\bibliography{references}
\end{document}